\documentclass[letterpaper]{article} 
\usepackage[preprint]{aaai2027}  
\usepackage[hyphens]{url}  
\usepackage{graphicx} 
\usepackage{natbib}  
\usepackage{caption} 
\usepackage{booktabs}
\usepackage{amsmath}
\usepackage{amssymb}
\usepackage{array}

\newcommand{\crossirt}{\textsc{CrossIRT}}
\newcommand{\finalrep}{\textsc{Final}}
\newcommand{\native}{\textsc{Native Process}}
\newcommand{\recon}{\textsc{Reconstructed Process}}
\newcommand{\recondet}{\textsc{Recon.\ det.}}
\newcommand{\semonly}{\textsc{Sem.-only}}

\title{CrossIRT: From Fragmented Agent Leaderboards to Transferable Process Signals}
\author{
    Beiduo Chen\textsuperscript{\rm 1,\rm 2}\thanks{Contribution during internship at Tencent.},
    Muxi Chen\textsuperscript{\rm 2},
    Chenchen Zhao\textsuperscript{\rm 2},
    Cheng Yang\textsuperscript{\rm 2},
    Hexuan Deng\textsuperscript{\rm 2},
    Geyuan Zhu\textsuperscript{\rm 2}, \\
    Sa Zhu\textsuperscript{\rm 2},
    Haolin Yang\textsuperscript{\rm 2},
    Zhaohua Zhang\textsuperscript{\rm 2},
    Yutao Huang\textsuperscript{\rm 2},
    Tianwen Jiang\textsuperscript{\rm 2},
    Jianhuan Zhuo\textsuperscript{\rm 2},
    Qiuyong Xiao\textsuperscript{\rm 2},
    Jihong Zhang\textsuperscript{\rm 2}\corresponding,
    Barbara Plank\textsuperscript{\rm 1}\corresponding
}
\affiliations{
    \textsuperscript{\rm 1}MaiNLP, LMU Munich, Germany \quad
    \textsuperscript{\rm 2}Tencent Hunyuan AI Data, China\\
    beiduo.chen@lmu.de, b.plank@lmu.de, jihongzhang@tencent.com
}

\usepackage{fancyhdr}
\fancypagestyle{hyheader}{%
  \fancyhf{}%
  \fancyhead[L]{\includegraphics[height=22pt]{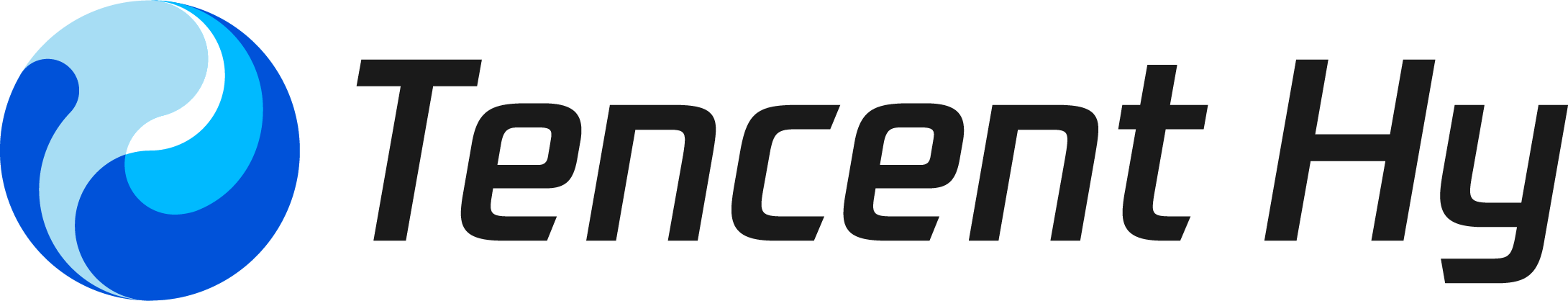}}%
  \fancyfoot[C]{\thepage}
}
\begin{document}

\maketitle
\thispagestyle{hyheader}

\begin{abstract}
    The rapid growth of agent benchmarks has produced increasingly fragmented
    leaderboards, raising a central measurement question: which benchmark signals
    reflect only task-specific competence, and which remain informative across
    evaluation regimes? We introduce CrossIRT, an Item Response Theory (IRT) framework
    that evaluates benchmark signals through two complementary criteria: local
    criterion validity and cross-benchmark predictive validity. Models act as
    respondents linking otherwise heterogeneous benchmark forms, enabling a unified
    audit of final outcomes and process representations. We apply CrossIRT to 48
    models from 13 model families across seven heterogeneous agent benchmarks.
    Final-score rankings vary sharply across benchmarks, and benchmark-native
    process metrics, while strongly informative within their original benchmarks,
    transfer only weakly across them. We then reconstruct finer process
    observations from trajectories and scoring artifacts already collected by
    these benchmarks, without generating additional agent rollouts. This
    rollout-free, benchmark-aware decomposition preserves local outcome relevance
    while recovering substantially stronger shared and transferable process
    structure. Learned-IRT and control analyses further show that the gain comes
    from grounded process construction rather than indiscriminately adding
    intermediate features. These findings establish cross-benchmark signal
    transfer as an explicit measurement objective and highlight agent trajectories
    as an underused resource for building more connected and informative
    evaluation systems.
\end{abstract}

\begin{links}
    \link{Code}{https://github.com/Mckysse/CrossIRT}
\end{links}


\section{Introduction}
\label{sec:introduction}

Agent benchmarks are proliferating across web navigation, tool use, software
engineering, realistic assistant tasks, health-oriented response evaluation, and
interactive environments
\cite{liang2023holistic,liu2023agentbench,zhou2024webarena,mialon2024gaia,
jimenez2024swebench,li2023apibank,patil2025bfcl,lu2025toolsandbox,
barres2025tau2bench,arora2025healthbench}. This diversity is necessary: an
agent must plan, act, use tools, maintain state, communicate, and recover from
failure, and no single task captures all of these behaviors. Yet each benchmark
defines its own environment, interaction protocol, scoring rule, and notion of
success, producing an increasingly fragmented evaluation landscape. Final
scores are useful within the benchmarks that define them, but offer no direct
account of what information is shared across evaluation regimes. A practical
step toward more general agent measurement is therefore to ask:
\emph{which benchmark signals are meaningful within their original benchmark
and remain informative when the benchmark changes?} This question concerns
the interpretations supported by evaluation signals rather than scores in
isolation \cite{kane2013validating}. It also requires more than comparing
leaderboards: raw correlations can be shaped by item difficulty,
discrimination, saturation, and benchmark composition
\cite{lalor2016building,vania2021comparing,rodriguez2021evaluation,
zhou2026lostbenchmarks}. The central evidence is whether information measured
in one evaluation regime predicts behavior in another, including under the
benchmark and scaffold shifts studied in recent agent evaluation work
\cite{ge2026agentpsychometrics,ndzomga2026efficientbenchmarking}.

\begin{table*}[t]
\centering
\begingroup
\fontsize{9}{10}\selectfont
\setlength{\tabcolsep}{3.8pt}
\renewcommand{\arraystretch}{1.02}
\begin{tabular*}{\textwidth}{@{\extracolsep{\fill}}lrl l@{}}
\toprule
\textbf{Benchmark} & \textbf{Used Set} & \textbf{Final Metric (Range)} & \textbf{Regime and Role} \\
\midrule
HealthBench~\cite{arora2025healthbench} & 300 & Overall score [0,1] & Physician-rubric health response evaluation \\
ToolSandbox~\cite{lu2025toolsandbox} & 129 & Similarity [0,1] & Stateful conversational tool-use scenarios \\
$\tau^2$-Bench~\cite{barres2025tau2bench} & 164 & Reward [0,1] & Policy-constrained customer-service tool use \\
AgentBoard~\cite{ma2024agentboard} & 90 & Progress rate [0,1] & Interactive environment progress tracking \\
BFCL~\cite{patil2025bfcl} & 800 & AST correctness [0,1] & Structured function-call correctness \\
API-Bank~\cite{li2023apibank} & 212 & API-call accuracy [0,1] & API selection and response grounding \\
Mind2Web~\cite{deng2023mind2web} & 200 & Step accuracy [0,1] & Web element and action prediction \\
\bottomrule
\end{tabular*}
\endgroup
\caption{Benchmark panel. All metrics are normalized, operationalizing success in different interaction regimes.}
\label{tab:benchmark-panel}
\end{table*}

Prior work has used Item Response Theory (IRT) to link heterogeneous test
items, compare evaluation sets, and analyze the measurement properties of NLP
and language-model benchmarks
\cite{lalor2016building,vania2021comparing,rodriguez2021evaluation,
kipnis2025metabench,polo2024sloth,zhou2026lostbenchmarks}. This perspective maps naturally onto our setting:
models act as respondents, benchmark observations as items, and heterogeneous
agent benchmarks as different test forms. Models evaluated across multiple
benchmarks then serve as common respondents that connect these otherwise
separate forms.
Therefore, we introduce \textbf{CrossIRT}, a framework for linking
and evaluating signals across agent benchmarks. CrossIRT examines two
complementary properties. \emph{Local criterion validity} asks whether a signal
preserves information about success in the benchmark that produced it, whereas
\emph{cross-benchmark predictive validity} asks whether signals observed on
source benchmarks remain informative for a held-out target benchmark. Together,
the two criteria yield a unified source-family by target-family audit for final
outcomes and intermediate representations.

Process signals are a particularly promising target for this audit. Unlike a
final outcome, an agent trajectory preserves intermediate decisions involving
tool selection, argument construction, state updates, grounding, progress, and
communication. Such evidence is already used for progress-based evaluation,
stateful tool use, function calling, web interaction, and rubric-guided response
assessment
\cite{ma2024agentboard,lu2025toolsandbox,patil2025bfcl,deng2023mind2web,
arora2025healthbench}, and prior work has demonstrated its value for diagnosing
multi-turn agent behavior
\cite{ma2024agentboard,fan2026agentprocessbench,lu2025agentrewardbench}.
We apply CrossIRT to 48 models from 13 model families across seven
heterogeneous agent benchmarks. Their final-score rankings vary sharply across
benchmarks. More importantly, the process metrics already defined by these
benchmarks are strongly informative locally but exhibit only limited
cross-benchmark transfer. Existing benchmarks therefore collect rich
intermediate evidence without yet organizing it into signals connecting
evaluation regimes.

Guided by this diagnosis, we reconstruct finer process observations from the
trajectories and scoring artifacts already collected by the seven benchmarks.
The reconstruction is rollout-free and benchmark-aware: it preserves the
behavioral structure of each task and requires no additional agent rollouts.
Under the same CrossIRT audit, these reconstructed signals retain strong local
outcome relevance while nearly doubling cross-benchmark rank transfer in
process space. Further learned-IRT and control analyses show that the
improvement is driven by grounded trajectory evidence and its process
construction, rather than by indiscriminately adding intermediate features.
The results reveal substantial measurement value hidden behind existing final
scores and motivate treating agent trajectories as first-class resources for
building more connected evaluation systems.

Our contributions are:
\begin{itemize}
    \item To the best of our knowledge, we are the first to formulate cross-benchmark process-signal transfer as a missing measurement
    problem in agent evaluation.
    \item We introduce CrossIRT, an Item Response Theory framework that evaluates
    benchmark signals through two complementary criteria: local and cross-benchmark validity. We apply it to a connected
    panel of 48 models across seven heterogeneous agent
    benchmarks.
    \item We find that benchmark-native process metrics remain
    largely benchmark-specific despite being locally informative. A
    benchmark-aware reconstruction of existing trajectories substantially
    improves transferable process structure without new agent rollouts,
    demonstrating the untapped measurement value of agent trajectories.
\end{itemize}


\section{Background and Motivation}
\label{sec:benchmark-question}

\paragraph{A Heterogeneous Agent Benchmark Panel.}
To make the cross-benchmark question concrete, we assemble a panel of 48 model markers from 13 model families, spanning Anthropic Claude, DeepSeek, Google Gemini, MiniMax, OpenAI GPT, xAI Grok, Tencent Hunyuan, ByteDance Doubao, Xiaomi MiMo, Zhipu GLM, Moonshot Kimi, Baidu ERNIE, and Alibaba Qwen
\cite{anthropic2025claude4,deepseekai2026deepseekv4,geminiteam2023gemini,
minimax2026m2series,openai2026gpt55,xai2026grok420,tencenthy2026hy3,
bytedanceseed2026seed2,xiaomimoteam2026mimov2flash,glm5team2026glm5,
kimiteam2025kimik2,ernieteam2026ernie5,qwenteam2025qwen3}.
\footnote{The model side uses a two-part measurement panel: 13 dense calibration markers selected to span model families and performance levels, and 35 sparse expansion markers that increase model diversity. This split is a coverage design: where sample IDs differ, raw native means are treated as descriptive benchmark outputs and linked benchmark signals are used in later analyses.}
These models are evaluated across seven heterogeneous agent benchmarks, yielding 336 model--benchmark cells and 253,420 clean row-level scoring records. As summarized in Table~\ref{tab:benchmark-panel}, the panel spans distinct interaction regimes and forms of agent behavior rather than interchangeable variants of the same task. This diversity is precisely what makes the benchmarks valuable, but it also means their scores inherit different task definitions and notions of success.

\begin{figure}[t]
\centering
\includegraphics[width=0.95\columnwidth]{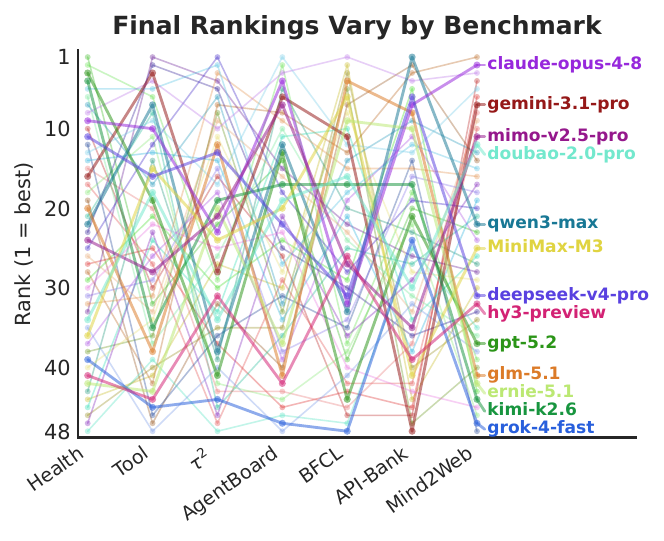}
\caption{Final-score rankings vary substantially across benchmarks. Each trace represents one model across the seven benchmark leaderboards; colors group related model families, and the calibration models are labeled on the right. Models move sharply as the benchmark regime changes, illustrating the fragmentation of isolated leaderboards.}
\label{fig:final-rank-ladder}
\end{figure}

\paragraph{Final Scores Reveal Fragmentation.}
Final scores are the natural starting point for evaluation: they are compact, aligned with each benchmark's task definition, and convenient for within-benchmark comparison. Yet the same compression that makes them useful also limits their meaning across benchmarks. A single score absorbs the task format, environment dynamics, interaction protocol, scoring granularity, and characteristic failure modes of the benchmark that produced it. Our panel makes this limitation visible. Figure~\ref{fig:final-rank-ladder} shows that model rankings vary sharply across the seven benchmarks: 44 of the 48 models move by at least 20 rank positions, and 30 move by at least 30 positions. Pairwise agreement is correspondingly weak, with a median Spearman correlation of only 0.212 across the 21 benchmark pairs and values ranging from $-0.197$ to $0.469$.
Item-level bootstrap yields benchmark rank reliabilities from $0.768$ to
$0.971$, indicating that sampling uncertainty contributes to, but does not
account for, observed cross-benchmark fragmentation.

This instability reflects both the value and the cost of benchmark diversity. A model that performs well in structured function calling need not perform equally well in web navigation, stateful customer service, or rubric-guided medical communication. Final outcomes therefore capture benchmark-specific success, but reveal little about which measured capabilities remain informative when the evaluation regime changes. Moreover, raw score correlations can be affected by item difficulty, discrimination, saturation, ranking reliability, and benchmark composition
\cite{lalor2016building,vania2021comparing,rodriguez2021evaluation,
zhou2026lostbenchmarks}. A principled cross-benchmark analysis must therefore move beyond leaderboard agreement and evaluate which benchmark signals genuinely connect different regimes.

\paragraph{Process Signals as a Cross-Benchmark Source.}
Agent trajectories retain intermediate evidence---such as tool use, grounding, state updates, and progress---that final outcomes compress away. Although such evidence supports fine-grained diagnosis, existing process metrics are typically designed for benchmark-local scoring objectives \cite{ma2024agentboard,lu2025toolsandbox,patil2025bfcl,deng2023mind2web,
arora2025healthbench,fan2026agentprocessbench,lu2025agentrewardbench}. Whether they remain informative across evaluation regimes is therefore an open measurement question.


\begin{table*}[t]
\centering
\begingroup
\fontsize{9}{10}\selectfont
\setlength{\tabcolsep}{4.2pt}
\renewcommand{\arraystretch}{1.02}
\begin{tabular*}{0.95\textwidth}{@{\extracolsep{\fill}}llll@{}}
\toprule
\textbf{Gate}
& \textbf{Observed Information}
& \textbf{Held-Out Components}
& \textbf{Predicted Target}
\\
\midrule
Local
& Signal family $r$ on benchmark $b$
& Model $m$ from map estimation
& Final outcome $y_{m,b}$
\\
Transfer
& Signal family $r$ on sources $\mathcal{B}\setminus\{t\}$
& Model $m$ from map estimation; target features for $m$
& Target signal $u_{m,t}^{(r')}$
\\
\bottomrule
\end{tabular*}
\endgroup
\caption{
The two CrossIRT validity gates. The local gate predicts a held-out model's
final outcome from signals observed within the same benchmark. The transfer
gate predicts its masked target response using signals from the remaining
benchmarks, while responses from the other models link the target form to the
connected panel.
}
\label{tab:crossirt-gates}
\end{table*}

\section{CrossIRT: Cross-Benchmark Evaluation}
\label{sec:crossirt-evaluation}

We propose CrossIRT, evaluating benchmark signals through two validity gates:
\emph{local criterion validity}, which asks whether a signal is meaningful
within the benchmark that produced it, and \emph{cross-benchmark predictive
validity}, which asks whether that information remains useful when the benchmark
changes. The ordering is deliberate: local validity is the prerequisite for a
transfer claim, while transfer validity tests whether the measured information
survives a change in benchmark regime.

\subsection{From IRT Linking to Signal Validation}
\label{ssec:why-irt}

CrossIRT uses two IRT principles that raw leaderboard correlation lacks.
Benchmark observations are heterogeneous items nested in distinct test forms,
and common model-system markers link these forms as shared respondents without
requiring common tasks or response scales. Prior IRT work primarily estimates
model and item properties or predicts task performance
\cite{kipnis2025metabench,polo2024sloth,zhou2026lostbenchmarks,ge2026agentpsychometrics,
ndzomga2026efficientbenchmarking}. CrossIRT instead treats the
\emph{signal family} as the object of validation: holding the linking protocol
fixed, we test whether its representation supports both local outcome
prediction and masked prediction on another benchmark. This separation
lets us attribute transfer differences to signal construction rather than to a
different estimator.

\subsection{Formal Setup}
\label{ssec:crossirt-formalization}

Let $\mathcal{M}$ denote the set of models and $\mathcal{B}$ the set of
agent benchmarks. For benchmark $b\in\mathcal{B}$, let
$\mathcal{J}_{b}^{(r)}$ denote the observations belonging to signal family
$r$. The framework treats $r$ abstractly: it may represent any
benchmark-derived signal defined over model--benchmark pairs.
For model $m\in\mathcal{M}$, benchmark $b\in\mathcal{B}$, and observation
$j\in\mathcal{J}_{b}^{(r)}$, let $z_{m,b,j}^{(r)}$ denote the observed
response.
Under the IRT view, this response reflects a
model-specific latent competence together with observation-specific
measurement properties:
\begingroup
\small
\[
z_{m,b,j}^{(r)}
\sim
p_{b,j}^{(r)}
\left(
z
\mid
\eta_{m,b,j}^{(r)},
\phi_{b,j}^{(r)}
\right),
\]
\endgroup
where $\eta_{m,b,j}^{(r)} = \left(\mathbf{a}_{b,j}^{(r)}\right)^{\!\top}\boldsymbol{\theta}_{m}^{(r)} - d_{b,j}^{(r)}$,
$\boldsymbol{\theta}_{m}^{(r)}$ denotes the latent competence measured
by signal family $r$, $\mathbf{a}_{b,j}^{(r)}$ is an
observation-specific discrimination or loading vector,
$d_{b,j}^{(r)}$ is a difficulty or location parameter, and
$\phi_{b,j}^{(r)}$ collects response-specific nuisance parameters. The
response family $p_{b,j}^{(r)}$ may vary across benchmarks and observations,
allowing the framework to accommodate binary checks, bounded scores, rubric
dimensions, and other heterogeneous signals.
This latent model supplies the measurement interpretation underlying CrossIRT.
Our primary audit then holds the aggregation and linking estimator fixed across
signal families, so differences in predictive validity isolate the information
organized by each representation rather than estimator flexibility.
For each model--benchmark pair, the available observations are mapped to
a benchmark-specific representation $\mathbf{q}_{m,b}^{(r)} = A_{b}^{(r)}(\{z_{m,b,j}^{(r)} : j\in\mathcal{J}_{b}^{(r)}\}) \in \mathbb{R}^{K_{b}^{(r)}}$,
where $A_{b}^{(r)}$ denotes the aggregation defined for signal family $r$ and
$K_{b}^{(r)}$ is the resulting representation dimension. Let $y_{m,b}\in[0,1]$ denote model $m$'s mean normalized official score on
its frozen subset of benchmark $b$.
CrossIRT then asks whether the information represented by
$\mathbf{q}_{m,b}^{(r)}$ supports prediction within the original benchmark
and across benchmark forms.

\subsection{Two Validity Gates}
\label{ssec:crossirt-gates}

As Table~\ref{tab:crossirt-gates} summarizes, both gates are evaluated out of sample over models: the held-out
model's target response is never used to fit its predictor.

\subsubsection{Local Criterion Validity.}
\label{ssec:local-gate}

The benchmark's official final outcome defines successful performance within
its evaluation regime. The local gate therefore asks whether signal family
$r$ preserves information about the final outcome of the benchmark that
produced it. For benchmark $b$, we predict $\widehat{y}_{m,b}^{(r\rightarrow f)} = g_{b}^{(r)}(\mathbf{q}_{m,b}^{(r)})$,
where $f$ denotes the final-outcome family. We instantiate
$g_{b}^{(r)}$ as a ridge predictor \cite{hoerl1970ridge} trained under
leave-one-model-out cross-validation. For held-out model $m$, its parameters
are estimated using $\mathcal{M}\setminus\{m\}$:
\begingroup
\scriptsize
\[
\begin{aligned}
\left(
\widehat{\alpha}_{b,-m}^{(r)},
\widehat{\boldsymbol{\beta}}_{b,-m}^{(r)}
\right)
=
\arg\min_{\alpha,\boldsymbol{\beta}}
&\sum_{m'\in\mathcal{M}\setminus\{m\}}
\Bigl[
y_{m',b}
-
\alpha
-
\left(\mathbf{q}_{m',b}^{(r)}\right)^{\!\top}
\boldsymbol{\beta}
\Bigr]^2
\\
&\qquad\qquad
+
\lambda
\left\|
\boldsymbol{\beta}
\right\|_2^2.
\end{aligned}
\]
\endgroup
The held-out prediction is $\widehat{y}_{m,b}^{(r\rightarrow f)} = \widehat{\alpha}_{b,-m}^{(r)} + (\mathbf{q}_{m,b}^{(r)})^{\!\top}\widehat{\boldsymbol{\beta}}_{b,-m}^{(r)}$.
The local gate anchors each signal family to the benchmark regime that
produced it, establishing benchmark-local relevance as the basis for testing cross-benchmark transfer.\footnote{$A_{b}^{(r)}$ mean-pools item scores by process family ($K_{b}^{(r)}\in[1,5]$; $0\%$ missing cells across all $336$ pairs). Imputation, constant-feature filtering, and mean centering (no variance scaling) are fit within each outer training fold. We fix $\lambda=0.1$; nested selection over $\{0.01,0.1,1,10,100\}$ retains the \textsc{Recon.}-vs.-\textsc{Native} gap ($\rho=0.218$ vs.\ $0.017$).}

\subsubsection{Cross-Benchmark Predictive Validity.}
\label{ssec:transfer-gate}

The transfer gate asks whether a signal family observed on source benchmarks
predicts a response on a target benchmark. For target benchmark
$t\in\mathcal{B}$, let $\mathcal{S}_{t}=\mathcal{B}\setminus\{t\}$
denote the source benchmarks. Model $m$'s source-side representation is $\mathbf{x}_{m,t}^{(r)} = \operatorname{concat}(\{\mathbf{q}_{m,s}^{(r)} : s\in\mathcal{S}_{t}\}) \in \mathbb{R}^{D_{t}^{(r)}}$,
where $D_{t}^{(r)}=\sum_{s\in\mathcal{S}_{t}} K_{s}^{(r)}$.
Let $u_{m,t}^{(r')}\in[0,1]$ denote the scalar target response on benchmark $t$: $u_{m,t}^{(f)}=y_{m,t}$, and for $r'\neq f$, $u_{m,t}^{(r')}$ is the item-weighted mean over a fixed $50\%$ held-out item split on $t$ (with sources restricted to their complementary $50\%$ split when $r$ and $r'$ share items). For each
held-out model $m$, CrossIRT estimates a linear linking map using only the
remaining models:
\begingroup
\scriptsize
\[
\begin{aligned}
\left(
\widehat{\alpha}_{t,-m}^{(r\rightarrow r')},
\widehat{\boldsymbol{\beta}}_{t,-m}^{(r\rightarrow r')}
\right)
=
\arg\min_{\alpha,\boldsymbol{\beta}}
\sum_{m'\in\mathcal{M}\setminus\{m\}}
&\Bigl[
u_{m',t}^{(r')}
-
\alpha
-
\left(\mathbf{x}_{m',t}^{(r)}\right)^{\!\top}\boldsymbol{\beta}
\Bigr]^2
\\
&+
\lambda
\left\|
\boldsymbol{\beta}
\right\|_2^2.
\end{aligned}
\]
\endgroup
The masked target response is predicted as $\widehat{u}_{m,t}^{(r\rightarrow r')} = \widehat{\alpha}_{t,-m}^{(r\rightarrow r')} + (\mathbf{x}_{m,t}^{(r)})^{\!\top}\widehat{\boldsymbol{\beta}}_{t,-m}^{(r\rightarrow r')}$.

\begin{table*}[t]
\centering
\begingroup
\fontsize{9}{10}\selectfont
\setlength{\tabcolsep}{2.2pt}
\renewcommand{\arraystretch}{1.04}
\begin{tabular*}{\textwidth}{
@{\extracolsep{\fill}}
l
l
l
@{}}
\toprule
\textbf{Benchmark}
& \textbf{Available Trajectory Evidence}
& \textbf{Reconstructed Process Observations} \\
\midrule
HealthBench & Physician rubrics and response evidence & Rubric evidence; response-quality observations \\
ToolSandbox & Milestones, minefields, tool-state traces & Goal progress; minefield avoidance; stateful tool use \\
$\tau^2$-Bench & Required actions, DB state, communication, termination & Action fulfillment; state grounding; communication \\
AgentBoard & Action validity, grounding, progress records & Action execution; environment progress \\
BFCL & Function selection, arguments, call count, no-call expectations & Function choice; argument validity; call structure \\
API-Bank & API planning, API calls, response grounding & API selection; execution; response grounding \\
Mind2Web & Web elements, actions, step-level predictions & Element grounding; action selection; full-step observations \\
\bottomrule
\end{tabular*}
\endgroup
\caption{Benchmark-aware reconstruction. \textsc{Native Process} retains
benchmark-released aggregations, whereas \textsc{Reconstructed Process}
decomposes their underlying evidence into separately scored observations.}
\label{tab:benchmark-process-reconstruction}
\end{table*}

For each target form, responses from the remaining models provide the linking
data, while the held-out model contributes only its signals from the source
benchmarks. This design imposes two complementary holdouts: the predicted
model is excluded from estimating the linking map; the target benchmark
contributes no input features for that model's prediction. CrossIRT therefore
tests whether information observed on other benchmark forms transfers to the
masked target response, rather than measuring association within the target
benchmark itself.
Repeating this procedure across source and target signal families produces a
source-family by target-family matrix. The $f\rightarrow f$ cell measures
outcome-level transfer (the final-score baseline). Signal-to-final
cells evaluate whether an intermediate representation predicts held-out task
success, while signal-to-signal cells test whether it recovers process
structure on a target benchmark whose input features are masked for that model.

\subsection{Evaluation Metrics}
\label{ssec:crossirt-metrics}

We evaluate each held-out target using: Mean
Squared Error (MSE) measures numerical prediction accuracy, with lower values
indicating closer recovery of the target scale \cite{gneiting2011point};
Spearman's rank correlation $\rho$, our primary transfer metric, measures
agreement between predicted and observed model rankings
\cite{spearman1904proof}; Pairwise Accuracy reports the proportion of non-tied
model pairs ordered correctly, providing a direct model-selection
interpretation related to concordance measures \cite{kendall1938new}. Metrics
are computed separately for each target benchmark and macro-averaged across
targets. Raw and effective non-constant feature counts are reported only as
representation-capacity diagnostics.
Paired uncertainty is assessed with an exact sign-flip test over the seven
target benchmarks and a 500-replicate family-cluster bootstrap.

\subsection{Auditing Existing Benchmark Signals}
\label{ssec:crossirt-baselines}

We first apply CrossIRT to the two signal families already provided by existing
agent benchmarks.

\paragraph{\textsc{Final}.}
The \textsc{Final} family contains each benchmark's official aggregate outcome
and serves as the outcome-level baseline. If final scores capture a shared
component of model competence, outcomes observed on source benchmarks should
predict performance on a held-out target benchmark. CrossIRT finds only modest
cross-benchmark rank prediction:
\textsc{Final}$\rightarrow$\textsc{Final} reaches a macro-averaged $\rho$ of $0.300$. Final outcomes therefore contain some shared information
about model strength, but remain strongly shaped by benchmark-specific tasks,
environments, and scoring rules.

\paragraph{\textsc{Native Process}.}
The \textsc{Native Process} family contains 29 intermediate metrics exposed by
the original benchmarks.
We remove fields that directly reveal the final outcome and aggregate the
remaining observations into dense benchmark-level representations.
These native metrics are strongly informative within the benchmarks that
produced them. Under the local criterion gate, they predict final outcomes with
a $\rho$ of $0.662$,
and pairwise accuracy of $0.791$. Their cross-benchmark performance is much
weaker: \textsc{Native Process} sources reach $\rho$ $0.250$ when predicting
held-out final outcomes and $0.251$ when predicting held-out native-process
targets. Thus, moving from final scores to intermediate metrics does not by
itself produce a shared measurement language. Existing process metrics provide
useful local diagnostics, but their organization still reflects
benchmark-specific objectives.

Together, these results answer our initial measurement question: both final outcomes and benchmark-native process
metrics contain some shared information, yet neither provides strong
cross-benchmark transfer. Crucially, the native metrics' strong local relevance
shows that the missing opportunity is not process information itself, but how
that information is organized for measurement across benchmarks. We therefore ask whether the same underlying
trajectories can be organized into signals that better connect benchmarks.


\section{Reconstructing Process Signals}
\label{sec:new-process-exploration}

The preceding audit isolates process representation as the remaining design
opportunity. We reorganize the same trajectories and
scoring artifacts into finer benchmark-grounded observations. This intervention
requires no additional agent rollouts and excludes final-outcome fields, allowing
us to test whether representation design alone can preserve local meaning while
improving cross-benchmark transfer.

\subsection{A Benchmark-Aware Reconstruction}
\label{ssec:new-process-construction}

Agent benchmarks expose different forms of intermediate evidence, so a single
generic schema would erase useful task structure. We therefore reconstruct each
benchmark through its native organization
(Table~\ref{tab:benchmark-process-reconstruction}).

\textsc{Native Process} retains benchmark-released intermediate aggregations,
whereas reconstruction returns to the underlying evidence and scores separable
decisions independently. For example, in a multi-turn BFCL task, a model moves a file in Turn~1 but fails to ground Turn~2 search arguments in the updated path; on $\tau^2$-Bench, a trajectory satisfies user communication ($1.0$) while failing multi-turn database state updates ($0.0$). Official outcomes collapse both trajectories to $0.0$, whereas deterministic reconstruction localizes both as state-propagation failures in $\mathbf{q}_{m,b}^{(r)}$ (consistent with strong BFCL$\rightarrow\tau^2$-Bench transfer, $\rho=0.561$; Supplement~S4.5).
Where structural evidence is insufficient, we add outcome-blinded semantic
annotations for response equivalence, rubric evidence quality, and
trajectory-grounded assertions. Two judges apply benchmark-specific criteria
to the relevant evidence and return structured labels without modifying the
original scores.\footnote{We use Qwen3.6-35B-A3B and DeepSeek-V4-Flash. Judges
do not observe model/provider identity, official final scores, rewards, or
success labels. Exact structured-label agreement across 16,793 doubly valid observations is
$0.655$ macro ($0.653$ pooled, lowest on HealthBench at $0.456$ and highest on $\tau^2$-Bench at $0.781$). Excluding evaluated
Qwen and DeepSeek markers increases
\textsc{Recon.}$\rightarrow$\textsc{Recon.} from $0.344$ to $0.420$.}
The final representation contains 913,099 hard-anchor observations and 17,500
semantic annotations, with 16,068 outcome-revealing rows quarantined.

\begin{figure*}[t]
\centering
\includegraphics[width=0.95\textwidth]{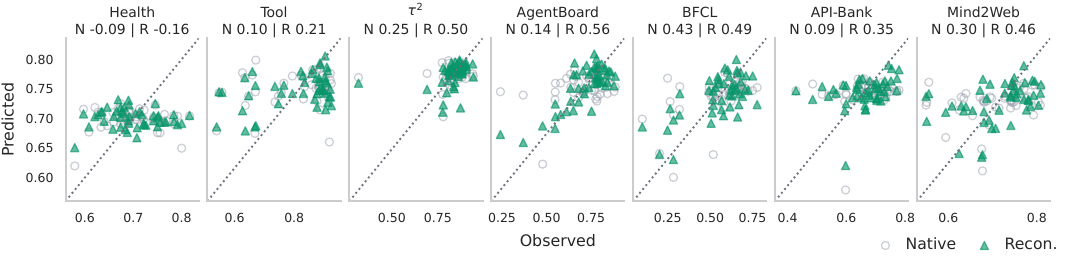}
\caption{
Model-level recovery of held-out \textsc{Reconstructed Process} targets. Each
point is one held-out model; panel titles report $\rho$ for
\textsc{Native} ($N$) and \textsc{Recon.} ($R$) sources on each target benchmark.
}
\label{fig:model-level-recon-recovery}
\end{figure*}

\begin{table}[t]
\centering
\begingroup
\fontsize{9}{10}\selectfont
\setlength{\tabcolsep}{4.2pt}
\renewcommand{\arraystretch}{1.08}
\begin{tabular}{lccc}
\toprule
\textbf{Representation} & \textbf{MSE$_{10^{-3}}\downarrow$} & \textbf{$\boldsymbol{\rho}\uparrow$} & \textbf{Pair Acc.$\uparrow$} \\
\midrule
\textsc{Native Process} & 7.41 & 0.662 & 0.791 \\
\textsc{Reconstructed Process} & 3.46 & 0.774 & 0.808 \\
\bottomrule
\end{tabular}
\endgroup
\caption{Macro-averaged local-final validity. \textsc{Reconstructed Process} preserves comparable local relevance.}
\label{tab:reconstructed-process-local}
\end{table}

\begin{table}[t]
\centering
\begingroup
\fontsize{9}{10}\selectfont
\setlength{\tabcolsep}{4.0pt}
\renewcommand{\arraystretch}{1.08}
\begin{tabular}{llccc}
\toprule
\textbf{Source} & \textbf{Target} & \textbf{MSE$_{10^{-3}}\downarrow$} & \textbf{$\boldsymbol{\rho}\uparrow$} & \textbf{Pair Acc.$\uparrow$} \\
\midrule
\textsc{Final} & \textsc{Final} &   8.26 & 0.300 & 0.602 \\
\textsc{Native} & \textsc{Final}  & 9.66 & 0.250 & 0.585 \\
\textsc{Recon.} &  \textsc{Final}  & 8.71 & 0.265 & 0.592 \\
\midrule
 \textsc{Final} & \textsc{Native} & 9.70 & 0.301 & 0.601 \\
\textsc{Native} & \textsc{Native} & 11.51 & 0.251 & 0.584 \\
 \textsc{Recon.}& \textsc{Native}  & 10.61 & 0.209 & 0.570 \\
\midrule
\textsc{Final}  & \textsc{Recon.}  & 7.65 & 0.309 & 0.605 \\
\textsc{Native} & \textsc{Recon.}  & 9.72 & 0.173 & 0.558 \\
\textsc{Recon.} & \textsc{Recon.} & \textbf{7.27} & \textbf{0.344} & \textbf{0.621} \\
\bottomrule
\end{tabular}
\endgroup
\caption{
Cross-benchmark results under the fixed CrossIRT transfer gate.
\textsc{Native} abbreviates \textsc{Native Process}; \textsc{Recon.}
abbreviates \textsc{Reconstructed Process}.
}
\label{tab:process-transfer-main}
\end{table}

\subsection{Reconstruction Evaluation}
\label{ssec:new-process-validity}

We first ask whether reconstruction retains benchmark-local meaning. Under the
same local gate, \textsc{Recon.} improves all three metrics over
\textsc{Native} (Table~\ref{tab:reconstructed-process-local}), and the
advantage persists when an entire model family is held out.
We then place \textsc{Recon.} into the full source--target audit.
Because different target blocks measure different objects, the representation
comparison must hold the target fixed.\footnote{\textsc{Recon.} is not designed as a strict superset of
\textsc{Native}. Hard-anchor reconstruction nearly preserves transfer
to native targets ($0.246$ vs. $0.251$), whereas semantic enrichment
reorients the representation toward the shared reconstructed process space
($0.209$).}
On held-out reconstructed-process
targets, reconstructed sources reach $\rho=0.344$, compared with $0.173$ for
native-process sources, while also improving MSE and pairwise accuracy
(Table~\ref{tab:process-transfer-main}). This is the basis for our claim of
stronger transferable process structure; process sources are designed to connect intermediate behavior across evaluation regimes rather than to replace \textsc{Final} as predictors of benchmark-specific final outcomes ($0.265$ vs.\ $0.300$ on \textsc{Final} targets).

\begin{figure}[t]
\centering
\includegraphics[width=0.8\linewidth]{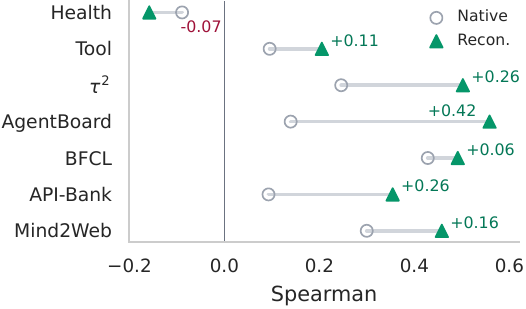}
\caption{
Target-level process transfer lift. Each row
compares \textsc{Native} and \textsc{Recon.} sources
when predicting held-out \textsc{Recon.} targets; the target-specific change of $\rho$ is reported.
}
\label{fig:target-process-transfer-lift}
\end{figure}

The gain is also not merely a re-expression of \textsc{Final}. Under nested
selection, adding reconstructed process to \textsc{Final} sources improves
macro-averaged rank transfer from $0.154$ to $0.252$ on \textsc{Recon.}
targets. After residualizing each target process representation against its
target \textsc{Final} within the outer training fold, the gain remains positive on
all seven targets under leave-one-model-out and six of seven under
leave-one-family-out evaluation.\footnote{Family-cluster bootstrap gives a
\textsc{Final+Recon.}-vs.-\textsc{Final} gain of $\Delta\rho=0.106$ (95\% confidence interval [CI] $[0.015,0.210]$). For
\textsc{Recon.}-vs.-\textsc{Native}, an exact target sign-flip test gives $\Delta\rho=0.171$, $p=0.0469$ (cluster CI $[-0.008,0.271]$; Supplement~S6). Under
leave-one-family-out, \textsc{Recon.} stays positive ($0.184$), while \textsc{Native} and \textsc{Final} fall to $-0.452$ and $-0.032$.}
The target-wise reconstruction gain is positive on six of seven benchmarks
(Figure~\ref{fig:target-process-transfer-lift}). Crucially, the transfer lift holds on the 13 calibration markers sharing identical items ($0.333$ vs.\ $0.174$) and under task-difficulty centering ($0.356$ vs.\ $0.184$), ruling out subset and task-difficulty confounding (Supplement~S6).

\begin{figure*}[t]
\centering
\includegraphics[width=0.95\linewidth]{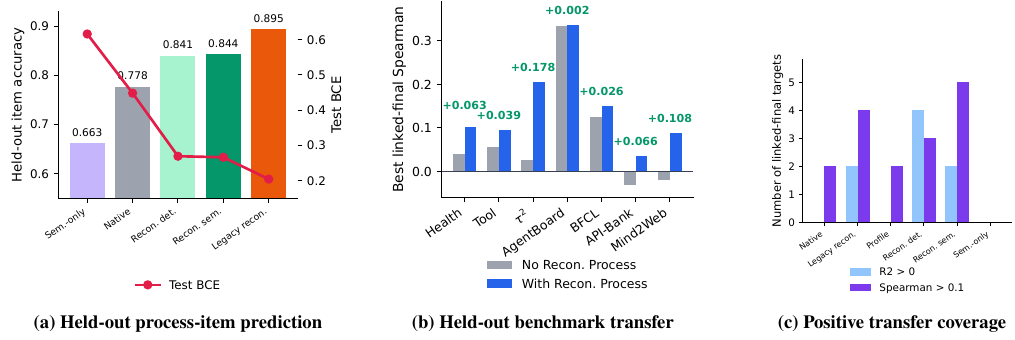}
\caption{
Learned-IRT analysis (BCE: binary cross-entropy; \textsc{Profile}: family-pooled baseline; Supplement~S4.4, S7).
}
\label{fig:learned-process-robustness}
\end{figure*}


\section{Analyses and Discussion}
\label{sec:analysis-discussion}

The fixed CrossIRT audit shows that reconstructed process signals transfer more
effectively across benchmarks. We next ask: whether this finding
still holds when the measurement parameters are learned directly from process
responses, and which parts of the reconstruction produce the gain.

\subsection{Learning Item Parameters}
\label{ssec:learned-process-measurement}

The main CrossIRT audit uses fixed benchmark-level representations. As a
complementary analysis, we fit learned IRT models that jointly estimate model
ability and the difficulty and discrimination of individual process items
\cite{lalor2016building,vania2021comparing}. We parameterize standard one- and
two-parameter IRT models with neural networks and evaluate them on both held-out
models and process items.\footnote{
The analysis also includes variants that infer item parameters from benchmark
and process metadata, represent process families with multiple latent
dimensions, or impose monotonicity.}
Figure~\ref{fig:learned-process-robustness}(a) shows that reconstructed
items remain predictable ($0.841$--$0.844$) above the $0.713$ majority base rate under learned parameters.
Moreover, an earlier step-node deterministic baseline
(\textsc{Legacy recon.}) achieves the highest held-out item accuracy ($0.895$) but weaker
cross-benchmark transfer. Item predictability is therefore not sufficient:
a useful process representation must also organize responses in a way that
connects benchmark regimes.
Figure~\ref{fig:learned-process-robustness}(b) provides the corresponding
transfer result. Across learned-IRT variants, adding
\textsc{Recon.} improves held-out rank prediction on
all seven targets (turning $\rho$ positive on API-Bank and Mind2Web),
persisting when item parameters and linking maps are learned.

\begin{table}[t]
\centering
\begingroup
\fontsize{9}{10}\selectfont
\setlength{\tabcolsep}{2.0pt}
\renewcommand{\arraystretch}{1.05}
\begin{tabular}{lcccc}
\toprule
\textbf{Source} & \textbf{Local $\boldsymbol{\rho}\uparrow$} & \textbf{MSE$_{10^{-3}}\downarrow$} & \textbf{Cross $\boldsymbol{\rho}\uparrow$} & \textbf{Pair Acc.$\uparrow$} \\
\midrule
\textsc{Native} & 0.662 & 9.72 & 0.173 & 0.558 \\
\textsc{Recon. det.} & 0.774 & 7.73 & 0.325 & 0.607 \\
\textsc{Recon. sem.} & \textbf{0.774} & \textbf{7.27} & \textbf{0.344} & \textbf{0.621} \\
\textsc{Sem.-only} & NA & 9.93 & 0.187 & 0.559 \\
\textsc{Random} & NA & 12.09 & -0.178 & 0.438 \\
\textsc{Shuffled sem.} & NA & 12.35 & -0.075 & 0.473 \\
\bottomrule
\end{tabular}
\endgroup
\caption{
Ablations on held-out \textsc{Recon.} targets (\textsc{Recon.\ sem.} = full \textsc{Recon.}; \textnormal{NA}: degenerate intercept-only output). Deterministic observations drive the gain; controls fail.
}
\label{tab:fixed-audit-ablation}
\end{table}

\subsection{Grounded Reconstruction Drives the Gain}
\label{ssec:neural-transfer-where}

The analyses distinguish two roles within the reconstructed representation.
Deterministic observations extracted from trajectory structure provide the
strongest numerical transfer, while outcome-blinded semantic annotations broaden
the recovery of model rankings. In
Figure~\ref{fig:learned-process-robustness}(c), calibrated transfer denotes a
target with positive $R^2$, whereas rank transfer denotes a target with
Spearman correlation above $0.1$. Deterministic reconstruction covers more
targets under the former criterion, and semantic-enriched reconstruction covers
more under the latter. Semantic-only observations (legacy average in Figure~4; S4.4) yield no positive
cases, showing semantic labels require grounded trajectories.

The fixed CrossIRT ablations lead to the same conclusion
(Table~\ref{tab:fixed-audit-ablation}). Deterministic reconstruction recovers
most of the transfer improvement, and adding the semantic layer produces the
strongest complete representation. Semantic-only, shuffled, and random controls
do not reproduce the gain. Thus, the improvement comes from reorganizing
benchmark-grounded behavioral evidence, rather than from adding more features
or semantic scores indiscriminately.
The result is also stable across low-to-moderate ridge penalties, training
fractions, and semantic-task filtering
variants. Only extreme regularization removes the signal.

\subsection{Implications for Agent Benchmark Design}
\label{ssec:analysis-implications}

\paragraph{Process transferability is a design property.}
Intermediate metrics are not automatically comparable simply because they
describe agent behavior. \textsc{Native Process} organizes progress, grounding,
and correctness around benchmark-specific objectives, whereas finer,
benchmark-grounded reconstruction exposes shared structure across forms.

\paragraph{Measurement and representation play complementary roles.}
IRT models how heterogeneous process items differ in difficulty and
discrimination; process construction determines which behavioral evidence
enters the measurement system. Flexible measurement is thus most useful
with grounded process observations.

\paragraph{Trajectories are evaluation resources.}
Final outcomes remain useful summaries of task-specific success, while process
signals provide an additional interface between evaluation regimes. Future
benchmarks should preserve auditable trajectories, separate intermediate from final
evidence, and test process metrics under both validity gates.


\section{Conclusion}
\label{sec:conclusion}

CrossIRT formulates cross-benchmark signal transfer as an explicit measurement
objective and distinguishes locally meaningful signals from those that remain
predictive across evaluation regimes. Across seven agent benchmarks, we find
that benchmark-native process metrics are locally informative but only weakly
transferable, while a rollout-free reconstruction of existing trajectories
substantially improves shared process structure without additional rollouts.
These results establish process representation as a central design choice for
agent evaluation and motivate preserving auditable
trajectories, exposing intermediate evidence, and evaluating process signals
locally and across benchmarks.


\FloatBarrier
\setcounter{secnumdepth}{0}
\setcounter{table}{0}
\renewcommand{\thetable}{S\arabic{table}}
\setcounter{figure}{0}
\renewcommand{\thefigure}{S\arabic{figure}}
\twocolumn[%
  \vbox{%
    \hsize\textwidth
    \linewidth\hsize
    \vskip 0.2in
    \centering
    {\LARGE\bf CrossIRT: Supplementary Material \par}
    \vskip 1.2em
  }%
]
\begin{abstract}
This supplementary material provides the technical and empirical details needed to audit the \crossirt{} analysis. We first document the seven-benchmark panel, the 48 model markers that connect the benchmark forms, and the coverage rules used to construct model--benchmark observations. We then specify the fixed local and transfer gates, including train-fold preprocessing, leave-one-model-out (LOMO) estimation, target masking, regularization, aggregation, and evaluation. The core of the supplement describes how benchmark trajectories and scorer artifacts are decomposed into outcome-blinded process observations, with benchmark-specific construction rules, leakage quarantine, semantic-annotation procedures, and worked examples. Finally, we report target-wise results, uncertainty estimates, leave-one-family-out (LOFO) analyses, reconstruction ablations, judge-overlap controls, and learned Item Response Theory (IRT) diagnostics. Together, these analyses support the interpretation in the main paper: benchmark-native process metrics are useful within their original evaluation regimes but transfer only weakly, whereas grounded, benchmark-aware reconstruction preserves local relevance and exposes substantially more process structure shared across benchmarks, without requiring additional agent rollouts.
\end{abstract}

\section{S1. Scope and Roadmap}
The main paper introduces \crossirt{} and reports the central local- and cross-benchmark findings. This supplement is organized to make those findings auditable. Section~S2 documents the benchmark forms, model markers, frozen evaluation subsets, and coverage structure used for linking. Section~S3 specifies the fixed \crossirt{} protocol and the two complementary holdouts that prevent a held-out model's target information from entering the transfer map. Section~S4 describes the benchmark-aware reconstruction of process observations, including the separation of deterministic trajectory evidence, semantic enrichment, and quarantined final-like fields. Sections~S5--S7 provide target-wise results, robustness analyses, and learned-IRT diagnostics. Section~S8 describes the public artifact groups accompanying the paper.

The supplement follows the same interpretation as the main paper. Local criterion validity establishes that a representation remains connected to success in the benchmark that produced it. Cross-benchmark predictive validity then asks whether the information organized by that representation survives a change in benchmark form. Comparisons between representations therefore hold the predicted target family fixed. In particular, the main transfer claim concerns improved recovery of held-out reconstructed-process targets; it does not claim that reconstructed process sources universally replace official final outcomes as predictors of benchmark success.

Throughout the supplement, \native{} denotes the intermediate aggregations released by the original benchmarks. \recon{} denotes the full benchmark-aware representation used in the main paper: deterministic grounded observations extracted from trajectory and scorer structure, supplemented by a limited layer of outcome-blinded semantic annotations. We use \recondet{} for the deterministic-only ablation and \semonly{} for the isolated semantic control. These variants are evaluated under the same \crossirt{} gates.

\section{S2. Benchmark and Model-Marker Panel}

\subsection{S2.1 Benchmark Selection and Frozen Subsets}
Cross-benchmark linking requires a connected respondent panel and a transparent account of the observations contributed by each benchmark form. The seven forms deliberately span different regimes, including rubric-guided response evaluation, stateful tool use, policy-constrained dialogue, interactive environment progress, structured function calling, API-grounded dialogue, and web action prediction~\cite{arora2025healthbench,lu2025toolsandbox,barres2025tau2bench,ma2024agentboard,patil2025bfcl,li2023apibank,deng2023mind2web}. This heterogeneity is not treated as noise to be eliminated: it is the condition under which \crossirt{} tests whether a signal retains information when the evaluation regime changes. Table~\ref{tab:bench} expands the benchmark-panel table in the main paper and supports the paper's Background and Motivation section. For the two most execution-intensive benchmarks, the 35 expansion markers are evaluated on fixed-seed uniform subsamples drawn from the anchor task pool (120 of 300 prompts on HealthBench; 52 of 129 scenarios on ToolSandbox; exact IDs in \texttt{data\_ids/}). Downsampling the 13 calibration markers to those exact 120- and 52-item subsets preserves full-set model rankings at $\rho=0.962$ and $\rho=0.934$, respectively.

\begin{table*}[t]
\centering
\scriptsize
\setlength{\tabcolsep}{3pt}
\begin{tabular}{p{0.13\textwidth}p{0.25\textwidth}p{0.22\textwidth}p{0.14\textwidth}p{0.20\textwidth}}
\toprule
Benchmark & Analysis subset & Frozen rule & Final outcome & Reconstruction evidence \\
\midrule
HealthBench & 300-case dense subset for calibration markers; frozen 120-case subsets for expansion markers & Fixed prompt IDs from frozen subset files & Overall rubric score in [0,1] & Physician rubric axes and response evidence \\
ToolSandbox & 129-scenario dense subset for calibration markers; frozen 52-scenario subsets for expansion markers & Frozen scenario-name lists over official scenarios & Scenario similarity / task success & Milestones, minefields, and tool-state traces \\
$\tau^2$-Bench & 164 retail and airline tasks; repeated trials for calibration markers & Frozen retail and airline task IDs & Task reward or pass-style success & Required actions, database state, communication checks, and natural-language assertions \\
AgentBoard & 90 ScienceWorld tasks used by the runnable local harness & Frozen ScienceWorld task IDs & Progress-rate / task success signal & Interaction turns, action validity, grounding, and progress logs \\
BFCL v4 & 800 examples across four multi-turn categories: base, long-context, missing-function, and missing-parameter & Category-stratified frozen examples & Abstract syntax tree (AST) and function-call correctness & Function-call predictions, expected calls, arguments, and parser-repair artifacts \\
API-Bank & 212 Level-1 and Level-2 API-dialog tasks in the frozen local snapshot & Frozen dialog file identifiers & API-call accuracy and response quality & API selections, execution traces, and response-grounding evidence \\
Mind2Web & 200 train-split web-action annotations selected by frozen IDs & Frozen annotation IDs with stratified expansion subsets & Step accuracy and element-action metrics & Element selection, operation, value and action, and step-level predictions \\
\bottomrule
\end{tabular}
\caption{Benchmark forms, frozen subsets, final outcomes, and intermediate evidence used for reconstruction. The forms span response evaluation, stateful tool use, policy-constrained dialogue, interactive environments, function calling, API-grounded dialogue, and web action prediction.}
\label{tab:bench}
\end{table*}

\subsection{S2.2 Connected Model-Marker Design}
We treat each evaluated model marker as a respondent in the linking design. The analysis uses 48 markers across 13 publication-level model families. All 48 markers contribute one scored cell to each of the seven benchmark forms, yielding the 336 model--benchmark cells reported in the main paper. The distinction between 13 dense calibration markers and 35 sparse expansion markers concerns item-level alignment and subset coverage within those cells, rather than missing benchmark-level observations. The calibration markers provide the densest shared item coverage available across forms, while the expansion markers broaden model-family and capability coverage through frozen benchmark-specific subsets. Where sample identifiers differ, benchmark-native means are treated as descriptive outputs, whereas the linked model--benchmark representations provide the common basis for \crossirt{} inference. Table~\ref{tab:fam} reports the family composition, and Table~\ref{tab:model-panel} lists the publication display names used in the PDF.

\begin{table}[t]
\centering
\scriptsize
\setlength{\tabcolsep}{3pt}
\begin{tabular}{lr}
\toprule
Model family & Markers \\
\midrule
Alibaba Qwen & 5 \\
Anthropic Claude & 5 \\
Baidu ERNIE & 2 \\
ByteDance Doubao & 5 \\
DeepSeek & 4 \\
Google Gemini & 5 \\
MiniMax & 4 \\
Moonshot Kimi & 2 \\
OpenAI GPT & 5 \\
Tencent Hunyuan & 1 \\
Xiaomi MiMo & 2 \\
Zhipu GLM & 5 \\
xAI Grok & 3 \\
\bottomrule
\end{tabular}
\caption{Publication-level model-family counts. The GPT-OSS-120B marker is grouped under OpenAI GPT for publication reporting.}
\label{tab:fam}
\end{table}

The model-family sources cited in the main paper also cover the model panel listed here~\cite{anthropic2025claude4,openai2026gpt55,geminiteam2023gemini,deepseekai2026deepseekv4,qwenteam2025qwen3,bytedanceseed2026seed2,glm5team2026glm5,kimiteam2025kimik2,minimax2026m2series,tencenthy2026hy3,ernieteam2026ernie5,xiaomimoteam2026mimov2flash,xai2026grok420}.

\begin{table*}[t]
\centering
\scriptsize
\setlength{\tabcolsep}{3pt}
\begin{tabular}{p{0.23\textwidth}p{0.17\textwidth}p{0.23\textwidth}p{0.17\textwidth}}
\toprule
Model marker & Family & Model marker & Family \\
\midrule
qwen3.5-flash & Alibaba Qwen & Doubao-Seed-2.0-Lite & ByteDance Doubao \\
qwen3.5-plus & Alibaba Qwen & Doubao-Seed-2.0-Pro & ByteDance Doubao \\
qwen3.6-plus & Alibaba Qwen & MiniMax-M2.1 & MiniMax \\
qwen3.7-plus & Alibaba Qwen & MiniMax-M2.5 & MiniMax \\
qwen3-max & Alibaba Qwen & MiniMax-M2.7 & MiniMax \\
anthropic-claude-haiku-4.5 & Anthropic Claude & MiniMax-M3 & MiniMax \\
anthropic-claude-4.6 & Anthropic Claude & Kimi-K2.5 & Moonshot Kimi \\
anthropic-claude-4.7 & Anthropic Claude & Kimi-K2.6 & Moonshot Kimi \\
anthropic-claude-4.8 & Anthropic Claude & Gemini-2.5-Flash & Google Gemini \\
anthropic-claude-sonnet-4.6 & Anthropic Claude & Gemini-2.5-Pro & Google Gemini \\
GPT-5 & OpenAI GPT & Gemini-3.1-Flash-Lite & Google Gemini \\
GPT-5.2 & OpenAI GPT & Gemini-3.1-Pro-Preview & Google Gemini \\
GPT-5.5 & OpenAI GPT & Gemini-3.5-Flash & Google Gemini \\
GPT-OSS-120B & OpenAI GPT & Hunyuan-Hy3-Preview & Tencent Hunyuan \\
o4-mini & OpenAI GPT & Grok-4.20-beta-0309-Non-Reasoning & xAI Grok \\
ERNIE-5.0-Thinking-Preview & Baidu ERNIE & Grok-4-Fast-Non-Reasoning & xAI Grok \\
ERNIE-5.1 & Baidu ERNIE & Grok-4 & xAI Grok \\
DeepSeek-Chat & DeepSeek & MiMo-v2.5 & Xiaomi MiMo \\
DeepSeek-Reasoner & DeepSeek & MiMo-v2.5-Pro & Xiaomi MiMo \\
DeepSeek-v4-Flash & DeepSeek & GLM-4.5 & Zhipu GLM \\
DeepSeek-v4-Pro & DeepSeek & GLM-4.6 & Zhipu GLM \\
Doubao-Seed-1.6 & ByteDance Doubao & GLM-4.7 & Zhipu GLM \\
Doubao-Seed-1.6-Flash & ByteDance Doubao & GLM-5 & Zhipu GLM \\
Doubao-Seed-1.6-Thinking & ByteDance Doubao & GLM-5.1 & Zhipu GLM \\
\bottomrule
\end{tabular}
\caption{The 48-marker analysis panel using publication display names (\texttt{schemas/model\_panel.csv}).}
\label{tab:model-panel}
\end{table*}

\subsection{S2.3 Sanitized Provenance and Reproducibility Boundary}
The benchmark panel in the main paper treats each benchmark as a distinct test form rather than as an exchangeable task collection. The accompanying public repository therefore provides the sanitized $48\times 7$ official benchmark outcome table and staged process item bank (\texttt{artifacts/frozen\_panel/}), frozen task identifiers (\texttt{data\_ids/}), exact cell coverage denominators, process-family and quarantine schemas (\texttt{schemas/}), and end-to-end reconstruction and audit scripts (\texttt{scripts/}, including \texttt{scripts/reproduce\_paper\_tables.py}). All model identifiers in these machine-readable artifacts use the 48 publication display names from Table~\ref{tab:model-panel}. The reproducibility claim is correspondingly scoped: all fixed \crossirt{} tables and robustness checks in the paper can be regenerated directly on CPU from the released frozen scored artifacts, whereas rerunning upstream benchmark rollouts on closed API models depends on external model availability through the pluggable model adapter.

\section{S3. CrossIRT Implementation Details}

\subsection{S3.1 Representation Construction}
For each model--benchmark cell, retained item observations are mean-pooled separately by process family after quarantined final-like fields are removed, yielding a benchmark-specific representation with one to five dimensions, as in the main paper. Unvisited mandatory checks (e.g., required tool calls or state updates after premature termination) are scored $0.0$ rather than dropped, while trajectory-conditional step checks average over observed events; consequently, across all $48\times 7=336$ pooled model--benchmark cells, the missing-feature rate is $0.0\%$. For a held-out target benchmark, the six available source representations are concatenated in a fixed benchmark order. Missing-value imputation (relevant to sparse item-level diagnostics), constant-dimension removal, and mean centering (without variance scaling, preserving bounded $[0,1]$ feature spread under isotropic ridge regularization) are fit strictly inside each outer training fold and applied unchanged to the held-out model or family (on the dense $336$-cell transfer panel, strict in-fold and pre-loop centering agree to $2.22\times 10^{-16}$). No preprocessing parameter is estimated from the held-out model's target features or target response. Table~\ref{tab:lineage} summarizes how benchmark scoring records become reconstructed process observations. The row-level observation counts therefore do not directly determine predictor capacity: before the \crossirt{} gates are fit, observations are aggregated into a small number of benchmark-specific process-family dimensions.

\begin{table}[t]
\centering
\scriptsize
\setlength{\tabcolsep}{3pt}
\begin{tabular}{p{0.24\columnwidth}p{0.18\columnwidth}p{0.47\columnwidth}}
\toprule
Stage & Count & Meaning \\
\midrule
Clean scoring records & 253,420 & Strict $48\times7$ IRT-ready long-form scoring records. \\
Normalized raw events & 2,224,689 & Turns, fields, checks, and event-level evidence rows. \\
Candidate process items & 1,094,028 & High-recall candidate observations extracted from raw events and native scores. \\
Merged process items & 946,667 & Deduplicated and validated staged process items. \\
Deterministic grounded observations & 913,099 & Primary reconstructed process layer. \\
Semantic annotations & 17,500 & Outcome-blinded auxiliary semantic annotations. \\
Quarantined final-like rows & 16,068 & Audit rows excluded from leakage-safe source and target representations. \\
Doubly scored semantic rows & 16,793 & Valid outputs from both semantic judges used for agreement. \\
\bottomrule
\end{tabular}
\caption{Data lineage from benchmark scoring records to reconstructed process observations. Existing trajectory and scorer evidence is expanded, deduplicated, screened for leakage, and aggregated into deterministic and auxiliary semantic process layers; no additional agent rollouts are generated.}
\label{tab:lineage}
\end{table}

\subsection{S3.2 Local and Transfer Gates}
All fixed-audit comparisons use the same aggregation, preprocessing, predictor class, outer holdout, and evaluation metrics. Table~\ref{tab:gates} summarizes the local, transfer, nested-selection, and family-holdout gates. The primary ridge penalty is fixed to $\lambda=0.1$ for every source--target comparison~\cite{hoerl1970ridge}; a fully nested analysis selects from $\{0.01,0.1,1,10,100\}$ using only the corresponding outer-training fold.

\begin{table*}[t]
\centering
\scriptsize
\setlength{\tabcolsep}{4pt}
\begin{tabular}{p{0.16\textwidth}p{0.30\textwidth}p{0.24\textwidth}p{0.22\textwidth}}
\toprule
Gate & Held out & Fit on & Audits \\
\midrule
Local criterion validity & One model within one benchmark & Other models from the same benchmark; preprocessing fit inside the fold & Whether a process representation remains connected to the benchmark's own final criterion. \\
Cross-benchmark transfer & One model and one target benchmark & Remaining models; held-out model contributes only the six source-benchmark representations & Whether source-benchmark signals recover the held-out target representation without target-feature or target-response leakage. \\
Nested regularization & Same outer split as transfer & Inner folds over training models only & Whether the result depends on choosing $\lambda=0.1$ after observing the target test fold. \\
Leave-one-family-out (LOFO) & One model family and one target benchmark & Other model families only & Whether same-family checkpoints or dense lineages drive the linking map. \\
\bottomrule
\end{tabular}
\caption{Fixed-audit gates and leakage boundaries. In the transfer gate, the held-out model's target features and target response are both masked.}
\label{tab:gates}
\end{table*}

Metrics are first computed separately for each target benchmark and then macro-averaged so that a benchmark with more items does not dominate the result. Spearman correlation~\cite{spearman1904proof} is the primary transfer metric because the central question concerns recovery of model ordering across benchmark forms. Mean Squared Error (MSE) assesses recovery on the target scale, and pairwise accuracy gives the fraction of non-tied model pairs ordered correctly.

\section{S4. Benchmark-Aware Process Reconstruction}

\subsection{S4.1 Design Principles}
The reconstruction reorganizes existing benchmark evidence rather than introducing a new evaluator. It follows four principles. First, each observation is benchmark-grounded: its scoring rule is defined from trajectory fields, scorer artifacts, rubric evidence, or task constraints already associated with the benchmark. Second, the representation is decompositional: aggregate outcomes are separated into decisions such as function choice, argument validity, action fulfillment, state grounding, communication, element selection, or step completion. Third, the construction is outcome-blinded: official rewards, success labels, overall correctness fields, and deterministic aliases of those fields are excluded from process source and target representations. Fourth, the mapping is auditable: every retained observation records its source evidence, process family, scoring rule, and leakage status.

This design preserves benchmark-specific behavioral structure rather than forcing all benchmarks into a single generic ontology. The shared measurement space is not created by assigning identical labels to different tasks; it is created by linking the resulting process representations through the common model panel and testing whether they predict masked responses on another benchmark form.

\subsection{S4.2 Human-Readable Reconstruction Rules}
Reconstruction is benchmark-aware at the level of evidence and scoring rules, but consistent at the level of measurement design. For action-centric benchmarks, aggregate outcomes are decomposed into separately auditable choices, arguments, state transitions, grounding decisions, communication checks, and intermediate progress. For rubric-guided response evaluation, where executable state transitions are unavailable, we retain rubric-specific evidence-response judgments under the same outcome-blinding requirement. Table~\ref{tab:process-schema} summarizes these decompositions. The resulting process families need not have identical labels across benchmarks: \crossirt{} asks whether their model-level response structure can nevertheless be linked through common respondents and predict masked responses on another benchmark form.

\begin{table*}[t]
\centering
\scriptsize
\setlength{\tabcolsep}{3.5pt}
\begin{tabular}{>{\raggedright\arraybackslash}p{0.12\textwidth}>{\raggedright\arraybackslash}p{0.19\textwidth}>{\raggedright\arraybackslash}p{0.22\textwidth}>{\raggedright\arraybackslash}p{0.29\textwidth}>{\raggedright\arraybackslash}p{0.10\textwidth}}
\toprule
Benchmark & Process family & Evidence & Observation rule & Type \\
\midrule
BFCL v4 & Function and argument validity & Expected and predicted calls and arguments & Callable, argument keys, argument values, and call structure are scored as separate decisions. & Deterministic \\
$\tau^2$-Bench & Action, state, and communication checks & Required actions, database (DB) checkpoints, task constraints & Required actions, post-action state, and communicated information are evaluated before final reward aggregation. & Deterministic / semantic \\
ToolSandbox & Milestones, minefields, and stateful tool use & Scenario milestones, minefield definitions, tool calls & Milestone satisfaction, forbidden-condition avoidance, and state updates are separated from overall task success. & Deterministic / semantic \\
AgentBoard & Action validity, grounding, and progress & Interaction logs and environment observations & Validity, grounding, and intermediate progress are tracked before final progress-rate aggregation. & Deterministic / semantic \\
API-Bank & API selection and response grounding & Dialog intent, API call, API response, assistant message & API choice, execution grounding, and response quality are separated from final API-call accuracy. & Deterministic / semantic \\
Mind2Web & Element, operation, and value grounding & Candidate elements and action annotations & Element selection, operation type, value, and full-step validity are separated from step accuracy. & Deterministic \\
HealthBench & Evidence-response and rubric quality & Rubric dimensions, evidence spans, answer spans & Response evidence is evaluated against rubric-specific requirements without revealing the overall score. & Semantic \\
\bottomrule
\end{tabular}
\caption{Human-readable reconstruction schema. The process families are benchmark-specific evidence decompositions rather than a manually imposed universal ontology.}
\label{tab:process-schema}
\end{table*}

\subsection{S4.3 Leakage Quarantine}
Leakage screening is applied before representation aggregation. We exclude official rewards and success labels, aggregate correctness fields, deterministic aliases of final outcomes, and post-hoc success summaries that cannot be decomposed into independently auditable intermediate checks. We retain decision-level observations only when they can be scored from trajectory state, scorer artifacts, task constraints, or rubric evidence without consulting the official final criterion. Quarantined rows remain in the audit artifacts together with their exclusion reason, but they never enter process source or target matrices. Table~\ref{tab:leakage} states the decision rules used for this screening step.
\begin{table*}[t]
\centering
\scriptsize
\setlength{\tabcolsep}{4pt}
\begin{tabular}{p{0.18\textwidth}p{0.22\textwidth}p{0.16\textwidth}p{0.34\textwidth}}
\toprule
Evidence type & Example & Status & Rationale \\
\midrule
Official reward or success & $\tau^2$ reward, ToolSandbox success & Excluded & Direct target outcome or deterministic alias of the final criterion. \\
Aggregate final correctness & BFCL overall AST correctness & Excluded & Collapses the full trajectory into an official final verdict. \\
Post-hoc success summary & Full-trajectory success label & Excluded unless decomposable & Retained only if independently auditable intermediate checks can be separated before aggregation. \\
Function-name match & Predicted versus expected BFCL function & Included & Decision-level check available without consulting final correctness. \\
Tool-state transition & Pre- and post-state in ToolSandbox or $\tau^2$-Bench & Included & Intermediate grounded evidence tied to environment state. \\
Semantic judge sees final score & Any official final label, reward, leaderboard rank, or model identity & Prohibited & Annotation inputs are outcome-blinded and model-identity-blinded. \\
\bottomrule
\end{tabular}
\caption{Leakage decision rules. Screening is applied before representation aggregation; quarantined rows are retained for audit but excluded from process source and target matrices.}
\label{tab:leakage}
\end{table*}

\subsection{S4.4 Semantic Annotation Protocol}
Deterministic trajectory structure does not cover every form of intermediate evidence. We therefore add a limited semantic layer for cases such as response equivalence, rubric-specific evidence quality, communication fulfillment, and trajectory-grounded assertions. The semantic layer is auxiliary: it is applied only to selected candidate observations for which a benchmark-grounded criterion and the relevant evidence can be presented without revealing the official outcome.

We select 2,500 outcome-blinded semantic candidates from each benchmark, yielding 17,500 candidates in total. Two judges independently receive the benchmark-specific criterion, the relevant task or trajectory evidence, and a structured output schema. They do not receive the evaluated model or provider identity, official final scores, rewards, task-success labels, or leaderboard information. Parser-valid outputs are those that satisfy the required structured schema. Of the 17,500 doubly requested annotations, 16,793 (95.96\%) produce valid structured outputs from both judges and enter the agreement calculation reported in Table~\ref{tab:judge}. The remaining 707 contain at least one parser-invalid or missing structured output and are not included in the agreement denominator.

The semantic layer is auxiliary rather than the sole basis of the result. Under the fixed audit, \recondet{} raises transfer to held-out \recon{} targets from $\rho=0.173$ for \native{} sources to $0.325$; adding semantic enrichment yields the strongest complete representation at $0.344$. Semantic-only, shuffled-semantic, and random controls do not reproduce this pattern. Thus the semantic component augments grounded trajectory evidence rather than replacing it. When both judges return parser-valid structured JSON outputs with continuous scores $s_1,s_2\in[0,1]$, the item score is consolidated by equal-weight averaging $\operatorname{clip}(0.5(s_1+s_2), 0, 1)$ (falling back to the valid judge on the $4.04\%$ singly valid rows); inter-judge agreement in Table~\ref{tab:judge} measures exact match on the discrete structured \texttt{category} label ($0.655$ macro across the seven benchmarks, $0.653$ pooled across the $16,793$ doubly valid rows).

\paragraph{Representation variants and shorthand.}
We use several shorthand labels to distinguish which benchmark evidence enters each process representation. \textsc{Final} denotes the official aggregate outcome released by a benchmark, such as task reward, overall similarity, AST correctness, or step accuracy; it is used as an outcome-level baseline and is not itself a process representation. \textsc{Native Process} denotes the benchmark-native or pre-existing process baseline available before our reconstruction. Depending on the benchmark, these signals include released rubric dimensions, milestone and minefield similarities, reward components, progress-related measures, category-level function-calling scores, response-quality measures, or element--action scores. Because these quantities were originally designed for benchmark-local diagnosis and scoring, they may still combine several behavioral decisions into one aggregate feature.

\textsc{Reconstructed Deterministic} denotes the deterministic component of our final reconstruction. It is derived directly from trajectory structure, task constraints, expected and predicted actions, scorer artifacts, intermediate environment states, and other independently auditable benchmark evidence. Aggregate outcomes are decomposed into finer observations---for example, function selection, argument-key validity, argument-value validity, call structure, required-action fulfillment, state grounding, communication, element selection, operation choice, and intermediate progress. No semantic judge is used in this variant, and all official outcomes, deterministic aliases of final scores, and other final-like rows are removed through the leakage-quarantine procedure described above. \textsc{Reconstructed Semantic} denotes the semantic-enriched reconstruction: it combines the same deterministic grounded observations with the limited set of outcome-blinded semantic annotations used when the relevant process property cannot be recovered reliably from executable or structural evidence alone. This is the complete \textsc{Reconstructed Process} representation used for the main CrossIRT results. \textsc{Semantic-only} removes the deterministic reconstructed layer and retains only semantic evidence, allowing us to test whether semantic annotations alone account for the observed transfer gain.

\textsc{Legacy Reconstructed} denotes an earlier deterministic reconstruction produced before the final event-grounded process bank was developed. In that pipeline, benchmark-specific extraction procedures converted trajectories and scorer outputs into a unified step-level process-node table. Each node recorded information such as its step type, step group, score, evidence source, and candidate process dimension, after which the resulting nodes were aggregated into model--benchmark process representations. This earlier pipeline covered the same seven benchmarks and model panel, but its observation units were inherited from the initial step-conversion rules rather than from the final item-level reconstruction and leakage-audit design. In particular, it did not use the final separation between deterministic grounded observations, semantic annotations, and quarantined final-like rows that defines \textsc{Reconstructed Semantic}. We retain \textsc{Legacy Reconstructed} only as a diagnostic baseline in the learned-IRT analysis: it tests whether the final event-grounded construction improves over an earlier, independently developed decomposition of the same broad trajectory resources, rather than comparing against an artificially weak or random baseline.

These labels distinguish signal construction, not changes to the CrossIRT estimator. Within each fixed-audit comparison, the representations are evaluated using the same aggregation interface, outer holdout, train-fold preprocessing, ridge predictor, and target-masking protocol. In Figure~4 of the main paper, \textsc{Semantic-only} and \textsc{Legacy Reconstructed} refer specifically to the corresponding legacy diagnostic sources used in the learned-IRT model grid. Thus, the figure's \textsc{Semantic-only} is the semantic-average representation from the earlier process-node pipeline, whereas \textsc{Semantic-only} in the fixed CrossIRT tables denotes the semantic-only component of the final reconstruction. This distinction affects only the diagnostic representation being supplied to learned IRT; it does not alter the definition of the primary \textsc{Reconstructed Process} representation or the fixed-audit comparisons supporting the paper's central claim.

\begin{table}[t]
\centering
\scriptsize
\setlength{\tabcolsep}{4pt}
\begin{tabular}{lrr}
\toprule
Benchmark & Valid both & Exact agreement \\
\midrule
HealthBench & 2,493 & 0.456 \\
ToolSandbox & 2,462 & 0.600 \\
$\tau^2$-Bench & 2,372 & 0.781 \\
AgentBoard & 2,239 & 0.728 \\
BFCL & 2,356 & 0.644 \\
API-Bank & 2,426 & 0.748 \\
Mind2Web & 2,445 & 0.629 \\
\bottomrule
\end{tabular}
\caption{Semantic judge exact structured-label agreement by benchmark. Agreement is computed only on observations with valid structured outputs from both judges.}
\label{tab:judge}
\end{table}

\subsection{S4.5 Worked Examples}
The representative examples in Table~\ref{tab:stateful-examples} illustrate how the same benchmark artifact induces three distinct views: an official final outcome, a benchmark-native intermediate aggregation, and a set of reconstructed process observations. The purpose is not to reinterpret the official score. Rather, the examples show which behavioral distinctions are lost by aggregation and which observations remain available for cross-benchmark measurement after final-like fields are removed. They are used for auditability, not for selecting favorable result rows.

\paragraph{BFCL worked example.} In one multi-turn BFCL item, the user first asks the model to move a document and then asks the model to search the moved document. The model performs the move but, when asked to search for budget-analysis sections, asks the user to specify the document instead of searching the moved document. The official AST correctness is 0.0 because the expected execution evidence is missing. The reconstructed view localizes this final failure to turn-level execution evidence and decomposes it into callable selection, argument checks, structure checks, and step-level execution observations.

\begin{table*}[t]
\centering
\scriptsize
\setlength{\tabcolsep}{4pt}
\begin{tabular}{p{0.13\textwidth}p{0.24\textwidth}p{0.25\textwidth}p{0.28\textwidth}}
\toprule
Benchmark & Official and native view & Reconstructed observations & Interpretation \\
\midrule
BFCL & Final AST correctness is 0.0 for the worked example described above. & Nineteen retained step-level execution observations have score 0.0 and pass the leakage screen. & The official final score is excluded from the process representation, while the failure location remains auditable. \\
ToolSandbox & A state-dependent tool-use scenario has milestone similarity 0.8227, minefield similarity 0.0, and overall similarity 0.8227. & Five stateful observations have scores 1.0, 1.0, 0.4681, 1.0, and 0.8227. & The trajectory contains partial milestone progress and a minefield failure; reconstruction exposes this profile instead of storing only one scenario score. \\
$\tau^2$-Bench & An airline-domain dialogue has final reward 0.0, database component 0.0, and communication component 1.0. & Action and state observations include scores 0.0, 0.0, 1.0, 0.0, 0.0, and 1.0. & Final reward is excluded as final-like, but communication and state-transition evidence remain available as process observations. \\
\bottomrule
\end{tabular}
\caption{Worked reconstruction mappings. Final, native, and reconstructed views retain different information about the same trajectory.}
\label{tab:stateful-examples}
\end{table*}

\paragraph{Cross-benchmark stateful grounding.}
Taken together, the three trajectories in Table~\ref{tab:stateful-examples} illustrate why reconstructed observations connect otherwise incompatible evaluation regimes. On BFCL, performing a Turn~1 file move in the trajectory while failing to ground Turn~2 search arguments in the updated path yields step-level execution failure ($0.0$) alongside $0.0$ official AST correctness. On ToolSandbox, satisfying intermediate milestones ($1.0, 0.8227$) while violating a stateful minefield constraint ($0.0$) is compressed into a single similarity scalar. On $\tau^2$-Bench, satisfying user-facing communication ($1.0$) while failing multi-turn database state updates ($0.0$) collapses task reward to $0.0$. Across all three benchmarks, deterministic reconstruction preserves the distinction between local turn execution/communication and multi-turn state propagation in $\mathbf{q}_{m,b}^{(r)}$ without consulting official final scores, directly supporting strong cross-benchmark transfer between stateful tool-use regimes (e.g., BFCL$\rightarrow\tau^2$-Bench $\rho=0.561$).

\FloatBarrier
\section{S5. Extended Fixed-Audit Results}

\subsection{S5.1 Fragmentation and Reliability}
The final-score panel remains fragmented: the median cross-benchmark final-score Spearman is 0.212, with a range from -0.197 to 0.469. Table~\ref{tab:rankrel} reports item-bootstrap rank reliability, showing that the fragmentation is not merely a sampling-noise artifact.

\begin{table}[t]
\centering
\scriptsize
\setlength{\tabcolsep}{3pt}
\begin{tabular}{lrrr}
\toprule
Benchmark & Mean $\rho$ & 95\% lo & 95\% hi \\
\midrule
HealthBench & 0.853 & 0.777 & 0.912 \\
ToolSandbox & 0.811 & 0.724 & 0.894 \\
$\tau^2$-Bench & 0.891 & 0.825 & 0.939 \\
AgentBoard & 0.774 & 0.652 & 0.859 \\
BFCL & 0.951 & 0.923 & 0.973 \\
API-Bank & 0.768 & 0.653 & 0.860 \\
Mind2Web & 0.971 & 0.954 & 0.983 \\
\bottomrule
\end{tabular}
\caption{Benchmark rank reliability from item bootstrap. Weak cross-benchmark rank agreement is not explained by unstable within-benchmark rankings.}
\label{tab:rankrel}
\end{table}

\subsection{S5.2 Local Criterion Validity}
The local gate establishes that a representation remains connected to the criterion defined by the benchmark that produced it before any cross-benchmark interpretation is made~\cite{kane2013validating}. Table~\ref{tab:local-macro} reports the canonical macro-averaged values used in the main paper, computed under the same leave-one-model-out preprocessing and ridge protocol as the transfer audit. \recon{} improves numerical, rank, and pairwise recovery over \native{}, showing that the increased cross-benchmark structure is not obtained by sacrificing benchmark-local relevance.

\begin{table}[t]
\centering
\scriptsize
\setlength{\tabcolsep}{4pt}
\begin{tabular}{lrrr}
\toprule
Representation & MSE $\times 10^3$ & Spearman & Pairwise \\
\midrule
\native{} & 7.41 & 0.662 & 0.791 \\
\recon{} & 3.46 & 0.774 & 0.808 \\
\bottomrule
\end{tabular}
\caption{Local criterion-validity macro values under the fixed leave-one-model-out gate. This gate is a validity prerequisite, not the primary transfer claim.}
\label{tab:local-macro}
\end{table}

\subsection{S5.3 Cross-Benchmark Predictive Validity}
Table~\ref{tab:transfer-matrix} expands the fixed 3-by-3 source--target audit from the main paper. Comparisons are made within a fixed target family. \finalrep{}$\rightarrow$\finalrep{} provides the outcome-level baseline, while process-to-process comparisons test whether source-benchmark process evidence recovers a masked process representation on the held-out target form. The central comparison is therefore \native{}$\rightarrow$\recon{} versus \recon{}$\rightarrow$\recon{}.

\begin{table*}[t]
\centering
\scriptsize
\setlength{\tabcolsep}{3pt}
\begin{tabular}{lrrrrrr}
\toprule
Source & Final & Native & Recon-Det & Recon & Sem-Only & Targets \\
\midrule
Final & 0.300 & 0.301 & 0.241 & 0.309 & 0.094 & 7 \\
Native & 0.250 & 0.251 & 0.130 & 0.173 & -0.064 & 7 \\
Recon-Det & 0.266 & 0.246 & 0.180 & 0.325 & 0.207 & 7 \\
Recon & 0.265 & 0.209 & 0.325 & 0.344 & 0.261 & 7 \\
Sem-Only & 0.147 & 0.129 & 0.188 & 0.187 & 0.226 & 7 \\
Random & -0.034 & -0.024 & -0.003 & -0.178 & -0.207 & 7 \\
Shuffled & -0.093 & 0.030 & -0.042 & -0.075 & 0.061 & 7 \\
\bottomrule
\end{tabular}
\caption{Macro Spearman transfer matrix under the fixed audit. Columns indicate the held-out target representation. Recon denotes \recon{}, and Recon-Det denotes the deterministic-only reconstruction. All target columns average over 7 benchmarks except Recon-Det (6 action-centric benchmarks, as HealthBench has no non-quarantined deterministic items). The main process-space comparison is \native{}$\rightarrow$\recon{} (0.173) versus \recon{}$\rightarrow$\recon{} (0.344).}
\label{tab:transfer-matrix}
\end{table*}

\paragraph{Model-level interpretation of Figure~2 in the main paper.}
Figure~2 in the main paper provides a model-level view of the same cross-benchmark transfer comparison summarized by the macro results. Each of its seven panels treats one benchmark---HealthBench, ToolSandbox, $\tau^2$-Bench, AgentBoard, BFCL, API-Bank, or Mind2Web---as the held-out target form. Within a panel, each point corresponds to one held-out model from the 48-marker panel. The model's \textsc{Reconstructed Process} response on the target benchmark is masked, and CrossIRT predicts that response using the model's process representations observed on the other six benchmarks together with the remaining models that link the source and target forms. Thus, the target shown in this figure is the held-out \emph{reconstructed-process representation}, not the benchmark's official final score. The horizontal axis gives the observed target response after benchmark-level aggregation, while the vertical axis gives the corresponding out-of-sample prediction. The dashed identity line marks perfect numerical recovery: points above the line are over-predicted, points below it are under-predicted, and distance from the line reflects target-scale prediction error. The figure overlays predictions obtained from \textsc{Native Process} sources and from \textsc{Reconstructed Process} sources under the same leave-one-model-out map, preprocessing procedure, and target mask. Each panel title reports the resulting Spearman correlations, denoted by \emph{N} for \textsc{Native Process} sources and \emph{R} for \textsc{Reconstructed Process} sources. These correlations measure recovery of the model ordering and should be interpreted together with the identity line: a representation may recover rankings even when its predictions are not perfectly calibrated on the target scale. The seven panels expose the target-wise structure hidden by a single macro average. Reconstructed sources improve rank recovery for six of the seven target benchmarks, with particularly clear gains for $\tau^2$-Bench, AgentBoard, API-Bank, and Mind2Web, while HealthBench remains the only negative target-wise difference. This variation is expected given the different forms of evidence represented by the benchmarks, ranging from executable actions and environment-state transitions to rubric-guided response assessment. Accordingly, Figure~2 supports the claim that the transfer improvement appears at the level of individual held-out models rather than arising only from matrix aggregation, while also showing that the strength and numerical calibration of the shared process signal remain benchmark-dependent. It does not imply that reconstructed process universally predicts official final outcomes better than final-score baselines, nor that the target responses are recovered without error; its specific role is to visualize improved model-level recovery of held-out \textsc{Reconstructed Process} targets from process evidence observed on other benchmark forms.

Reconstructed sources improve macro-averaged rank recovery from 0.173 to 0.344, reduce MSE from $9.72\times10^{-3}$ to $7.27\times10^{-3}$, and improve pairwise accuracy from 0.558 to 0.621. The target-wise gain is positive on six of seven benchmarks (Table~\ref{tab:target-deltas}). Inspecting single-source $7\times 7$ benchmark-pair transfer confirms a clear structural pattern: benchmarks with executable actions and environment-state updates transfer strongly to one another (e.g., Mind2Web$\rightarrow$AgentBoard $\rho=0.628$, BFCL$\rightarrow\tau^2$-Bench $\rho=0.561$, BFCL$\rightarrow$AgentBoard $\rho=0.516$), and across the six action-centric benchmarks the reconstructed target's split-half Spearman--Brown reliability ceiling averages $\rho=0.759$ (on which \recon{}$\rightarrow$\recon{} reaches $\rho=0.428$). By contrast, HealthBench is the only target with a negative delta ($\Delta\rho=-0.069$): its process evidence relies purely on static rubric-graded medical prose with compressed model-score spread ($\text{std}=0.045$) and the lowest inter-judge agreement ($0.456$). We therefore base the claim on the paired six-of-seven pattern and the macro improvement, rather than asserting uniform improvement on every benchmark.

\begin{table*}[t]
\centering
\scriptsize
\setlength{\tabcolsep}{4pt}
\begin{tabular}{lrrrrrrr}
\toprule
Target & Native $\rho$ & Recon $\rho$ & $\Delta\rho$ & Native MSE & Recon MSE & Native pair & Recon pair \\
\midrule
HealthBench & -0.089 & -0.158 & -0.069 & 0.00322 & 0.00324 & 0.470 & 0.456 \\
ToolSandbox & 0.095 & 0.205 & 0.110 & 0.01331 & 0.01104 & 0.529 & 0.570 \\
$\tau^2$-Bench & 0.246 & 0.502 & 0.256 & 0.00811 & 0.00746 & 0.580 & 0.683 \\
AgentBoard & 0.140 & 0.558 & 0.419 & 0.01525 & 0.00629 & 0.546 & 0.698 \\
BFCL & 0.428 & 0.491 & 0.063 & 0.01688 & 0.01336 & 0.652 & 0.672 \\
API-Bank & 0.093 & 0.354 & 0.261 & 0.00662 & 0.00542 & 0.527 & 0.622 \\
Mind2Web & 0.300 & 0.458 & 0.158 & 0.00462 & 0.00411 & 0.605 & 0.645 \\
\midrule
Macro & 0.173 & 0.344 & 0.171 & 0.00972 & 0.00727 & 0.558 & 0.621 \\
\bottomrule
\end{tabular}
\caption{Target-wise transfer to held-out \recon{} representations. Each row compares \native{} and \recon{} sources under the same target representation and leave-one-model-out transfer gate. The macro row averages the seven targets equally.}
\label{tab:target-deltas}
\end{table*}

\FloatBarrier
\section{S6. Robustness and Alternative Explanations}
The robustness analyses are organized around alternative explanations for the primary transfer result. Table~\ref{tab:robust} summarizes the diagnostic, result, and interpretation for each check. Nested regularization tests whether the gain depends on a fixed ridge penalty. Leave-one-family-out evaluation tests whether nearby checkpoints from the same model lineage drive the linking map. Deterministic-only, semantic-only, random, and shuffled-semantic controls test whether the gain follows from grounded reconstruction rather than representation size or arbitrary auxiliary features. Target-final residualization and \finalrep{}+\recon{} models test whether reconstructed process information is reducible to final-score structure. Finally, the judge-family exclusion analysis tests whether overlap between judge families and evaluated model families explains the result.

\begin{table*}[t]
\centering
\scriptsize
\setlength{\tabcolsep}{4pt}
\begin{tabular}{>{\raggedright\arraybackslash}p{0.22\textwidth}>{\raggedright\arraybackslash}p{0.27\textwidth}>{\raggedright\arraybackslash}p{0.20\textwidth}>{\raggedright\arraybackslash}p{0.23\textwidth}}
\toprule
Alternative explanation & Diagnostic & Primary result & Interpretation \\
\midrule
Regularization selection & Nested ridge over $\{0.01,0.1,1,10,100\}$ inside the outer training fold & Nested selection retains the reconstructed-versus-native gap ($\rho=0.218$ vs.\ $0.017$) and \finalrep{}+\recon{} over \finalrep{} ($0.252$ vs.\ $0.154$). & Main gain is not selected on the held-out target test fold. \\
Dependence on related model checkpoints & Leave-one-family-out (LOFO) linking map & \recon{} remains positive ($\rho=0.184$), whereas \native{} and \finalrep{} fall to $-0.452$ and $-0.032$. & Shared process signal is not only nearby checkpoint reuse. \\
Unequal frozen item subsets & Evaluate Dense-13 calibration markers sharing identical items & Dense-13: \recon{} $\rho=0.333$ vs.\ \native{} $0.174$ ($\Delta\rho=+0.159$). & Transfer lift holds on identical task sets without subset confounding. \\
Task-difficulty differences & Subtract cross-model task mean prior to process-family pooling & \recon{} reaches $\rho=0.356$ vs.\ \native{} $0.184$ ($\Delta\rho=+0.171$). & Explicit item/task location centering preserves and slightly strengthens transfer. \\
Representation-capacity control & Random process and shuffled-semantic controls & Random and shuffled controls are negative or near zero in the \recon{} target column. & Gain requires grounded reconstruction, not merely more features. \\
Potential judge-family overlap & Exclude evaluated Qwen and DeepSeek markers, then refit maps & \recon{}$\rightarrow$\recon{} rises from 0.344 to 0.420 (vs.\ \native{} $0.218$). & The pattern is inconsistent with an advantage caused by judge-family overlap. \\
Dependence on final-score structure & Residualize target process against target final within the training fold & \finalrep{}+\recon{} retains positive residualized rank gain on 7/7 LOMO and 6/7 LOFO targets. & Reconstructed signal is not reducible to a linear or quadratic re-expression of final scores. \\
Target-level uncertainty & Exact target-wise sign-flip test & Six of seven targets positive; $\Delta\rho=0.171$, two-sided $p=0.0469$. & The primary claim is target-level and paired, not a large unpaired grid test. \\
\bottomrule
\end{tabular}
\caption{Robustness analyses for alternative explanations of the primary transfer gain. All comparisons preserve the outer target masking used by the fixed \crossirt{} audit unless otherwise stated.}
\label{tab:robust}
\end{table*}

\subsection{Statistical Procedure}
The primary inferential comparison is the target-wise Spearman difference between \recon{}$\rightarrow$\recon{} and \native{}$\rightarrow$\recon{} transfer. Because the unit of generalization is the target benchmark, we compute an exact two-sided sign-flip test over the seven paired target differences. The observed mean difference is $\Delta\rho=0.171$, with six of seven targets positive and an exact $p=0.0469$. Table~\ref{tab:boot} additionally reports a family-cluster bootstrap that resamples model families and repeats the full evaluation; these intervals quantify sensitivity to the composition of the model panel rather than replacing the target-level test.

The exact sign-flip test and the family-cluster bootstrap address different sources of uncertainty. The sign-flip test treats the seven target benchmarks as the paired units of generalization. The bootstrap instead resamples model families and repeats the full evaluation, thereby perturbing respondent composition and effective family weighting. Its bootstrap center therefore need not equal the original target-macro difference, and an interval crossing zero indicates sensitivity to model-family composition rather than contradicting the paired target-level result.

\begin{table}[t]
\centering
\scriptsize
\setlength{\tabcolsep}{4pt}
\begin{tabular}{p{0.45\columnwidth}rrr}
\toprule
Comparison & Mean $\Delta\rho$ & Lo & Hi \\
\midrule
Recon vs. Native on Recon target & 0.135 & -0.008 & 0.271 \\
Recon vs. Final on Recon target & 0.040 & -0.074 & 0.142 \\
Final+Recon vs. Final on Recon target & 0.106 & 0.015 & 0.210 \\
Final+Recon vs. Final on Final target & 0.060 & -0.019 & 0.164 \\
\bottomrule
\end{tabular}
\caption{Family-cluster bootstrap intervals over 500 replicates. While the standalone rank interval for Recon vs.\ Native ($[-0.008,0.271]$) reflects sensitivity to model-family weighting, its numerical error reduction excludes zero ($\Delta\text{MSE}$ 95\% confidence interval (CI) $[-4.2,-0.2]\times 10^{-3}$) and complements the paired target-level sign-flip test ($p=0.0469$).}
\label{tab:boot}
\end{table}

\section{S7. Learned IRT Diagnostic}
\begin{table*}[t]
\centering
\scriptsize
\setlength{\tabcolsep}{4pt}
\begin{tabular}{lrrr>{\raggedright\arraybackslash}p{0.32\textwidth}}
\toprule
Target & Legacy recon. $\rho$ & Reconstructed Process $\rho$ & $\Delta\rho$ & Best envelope configuration \\
\midrule
HealthBench & 0.039 & 0.102 & 0.063 & Linked-final head; provider-held-out validation \\
ToolSandbox & 0.057 & 0.096 & 0.039 & Linked-final head; provider-held-out validation \\
$\tau^2$-Bench & 0.027 & 0.205 & 0.178 & \recon{} item-feature 2PL; continuous loss \\
AgentBoard & 0.334 & 0.336 & 0.002 & \recondet{} item-feature 2PL; small MLP head \\
BFCL & 0.124 & 0.150 & 0.026 & \recondet{} neural 2PL; small MLP head \\
API-Bank & -0.031 & 0.035 & 0.066 & Linked-final head; provider-held-out validation \\
Mind2Web & -0.019 & 0.089 & 0.108 & Linked-final head; provider-held-out validation \\
\bottomrule
\end{tabular}
\caption{Learned-IRT diagnostic envelope (corresponding to \emph{No Recon.\ Process} vs.\ \emph{With Recon.\ Process} in Figure~4b; \emph{Linked-final head} fits the transfer head via anchor-linked normalized final scores). The fixed audit remains the primary estimator for the controlled representation comparison.}
\label{tab:learned}
\end{table*}
The fixed \crossirt{} audit deliberately holds the linking estimator constant so that differences can be attributed to signal construction. As a complementary diagnostic, we fit learned IRT models that estimate model ability together with item difficulty and discrimination from process responses. For each held-out target benchmark $t$, item parameters and respondent abilities $\boldsymbol{\theta}_m^{(-t)}$ are trained strictly on the six source benchmarks $\mathcal{B}\setminus\{t\}$ (where held-out reconstructed source-item binary accuracy reaches $0.844$, and $0.895$ for \textsc{Legacy recon.}, vs.\ the $0.713$ majority-class prevalence base rate in Figure~4a), and the transfer head to target $t$ is fit using only outer-training models. The candidate analyses include one- and two-parameter logistic (1PL/2PL) formulations, item-feature parameterizations, multidimensional process representations, ridge heads, and small multilayer perceptron (MLP) heads; target-test responses are not used when fitting any model.

This parameterization also provides a natural extension path when interaction protocols shift mid-trajectory (e.g., moving from open-ended user clarification to structured API execution and database state mutation) or when new agent benchmarks are added: turn-level events route dynamically into seven functional families (\texttt{D1}--\texttt{D7}, spanning planning, grounding, execution, state tracking, verification, communication, and evidence quality) whose item parameters are conditioned on phase metadata via item-feature 2PL, and candidate process signals from new benchmarks can be screened sequentially for non-final auditability, Gate~1 local validity, split-half reliability, and Gate~2 incremental transfer.

Table~\ref{tab:learned} reports the learned-IRT diagnostic envelope corresponding to Figure~4(b) in the main paper, comparing the best held-out transfer obtained across pre-reconstruction baselines (\emph{No Recon.\ Process} in Figure~4b, including \textsc{Legacy recon.}) against the full envelope after introducing the \recon{} bank (\emph{With Recon.\ Process}). Because the best-performing configuration may differ across targets, this analysis is interpreted as a diagnostic upper-bound envelope rather than as the primary controlled representation comparison. The fixed audit remains the basis of the paper's central claim.

\section{S8. Reproducibility Scope}
The accompanying public code and data repository provides: (i) the sanitized $48\times 7$ official outcome panel and 946,667-row staged process item bank (\texttt{artifacts/frozen\_panel/}, keyed by the 48 publication display markers in \texttt{schemas/model\_panel.csv}); (ii) frozen benchmark subset task identifiers (\texttt{data\_ids/}) and exact 336-cell coverage denominators; (iii) benchmark and runtime configurations, deterministic reconstruction, leakage-quarantine, and outcome-blinded dual-judge schemas and prompts (\texttt{configs/}, \texttt{schemas/}, \texttt{prompts/}, \texttt{examples/}); and (iv) the complete pipeline (\texttt{scripts/00}--\texttt{14}) together with one-command reproduction of the fixed-audit tables and robustness checks (\texttt{scripts/reproduce\_paper\_tables.py}). Raw third-party benchmark datasets and unredacted closed-model transcripts are not redistributed directly and are accessed via \texttt{scripts/rollout/00\_setup\_benchmarks.py} and the external backend adapter (\texttt{docs/backend.md}).

\FloatBarrier

\end{document}